\documentclass[conference]{IEEEtran}

\usepackage[T1]{fontenc}
\usepackage{times}
\usepackage[numbers]{natbib}
\usepackage[bookmarks=true]{hyperref}
\hypersetup{hidelinks}
\usepackage{amsmath,amssymb}
\usepackage{booktabs}
\usepackage{graphicx}
\usepackage{capt-of}

\makeatletter
\g@addto@macro\ps@IEEEtitlepagestyle{%
  \def\@oddfoot{\normalfont\footnotesize
    \rlap{\rule[11pt]{0.4\columnwidth}{0.4pt}}%
    Corresponding author's email: \href{mailto:xuetao@linkerbot.cn}{\texttt{xuetao@linkerbot.cn}}\hfil}%
  \let\@evenfoot\@oddfoot
}
\makeatother

\begin{document}
\title{%
  \texorpdfstring{\makebox[\textwidth][l]{\includegraphics[width=1.6in]{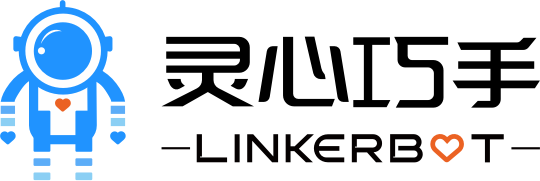}}\\[5pt]}{}%
DexDual: Coordination-Aware and Contact-Guided Action Generation for High-DoF Bimanual Dexterous Manipulation
}
\author{%
  \IEEEauthorblockN{Di Wu\textsuperscript{1,2,*}, Hongqing Liu\textsuperscript{1,*},
    Jiahao Zhu\textsuperscript{1}, Wei Chai\textsuperscript{3,1},
    Xuetao Xing\textsuperscript{1,$\dagger$}, Huaxia Xia\textsuperscript{1}}
  \IEEEauthorblockA{\textsuperscript{1}Linkerbot EvoLabs \qquad
    \textsuperscript{2}Southeast University \qquad
    \textsuperscript{3}Beihang University\\[4pt]
    \textsuperscript{*}\,Equal contribution \qquad
    \textsuperscript{$\dagger$}\,Corresponding author}
}
\IEEEoverridecommandlockouts
\IEEEaftertitletext{%
  \vspace{-6pt}%
  \noindent\begin{minipage}{\textwidth}
    \centering
    \includegraphics[trim=0bp 1bp 0bp 7bp,clip,width=0.86\linewidth]{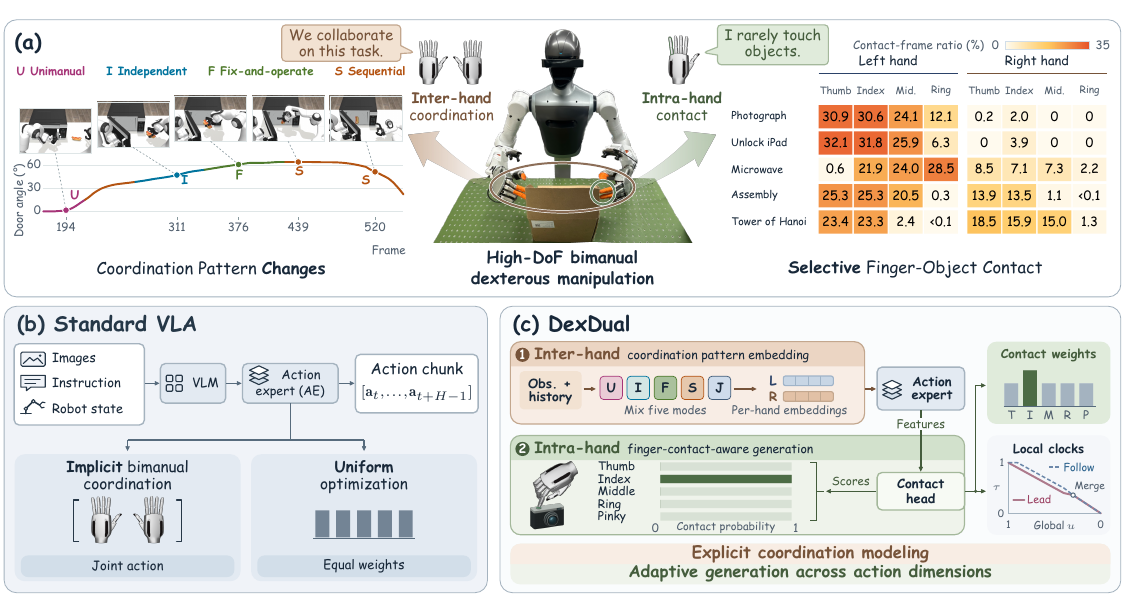}
    \captionof{figure}{\textbf{Bimanual coordination and per-finger contacts in dexterous manipulation.}
    (a) The microwave task (left) illustrates phase-dependent bimanual coordination patterns, while the heatmap (right) shows per-finger object-contact ratios across DexJoCo tasks for the four-finger Allegro Hands.
    (b) A standard VLA uses a VLM to encode inputs and an action expert (AE) to generate a continuous bimanual action chunk.
    (c) DexDual injects predicted coordination-pattern embeddings into action tokens and uses future per-finger contact predictions to adapt joint-level loss weights and asynchronous local flow times.}
    \label{fig:1}
  \end{minipage}\par\vspace{2pt}%
}
\maketitle

\begin{abstract}
Existing methods typically treat both hands' multi-joint actions as a unified whole, without explicitly modeling dynamic inter-hand coordination or intra-hand finger-object contact, limiting adaptation to changing global coordination and local physical-interaction demands.
To address this issue, we propose DexDual, an action-generation framework for high-DoF bimanual dexterous manipulation. First, we propose Bimanual Collaboration Pattern Embedding, which maps bimanual coordination patterns to action-token embeddings to explicitly model dynamic functional coordination between the two hands.
Second, we propose a contact-guided action-dimension-adaptive generation mechanism that uses predicted future per-finger contact probabilities to dynamically adjust the Flow Matching loss weights of the corresponding finger joints.
In addition, we design a contact-prediction-guided asynchronous Flow Matching mechanism that assigns local denoising clocks to different action dimensions according to per-frame, per-finger contact probabilities, thereby prioritizing the denoising of action dimensions associated with critical physical interactions.
Across the five bimanual tasks in DexJoCo, DexDual achieves average success rates of 56.67\% and 41.73\% under object- and full-randomization settings, respectively, exceeding $\pi_{0.5}$ by 24.77 and 23.43 percentage points. It also achieves favorable closed-loop performance on selected bimanual tasks in DexJoCo-X and Bench2Dex and is validated on two real-robot bimanual dexterous manipulation tasks.
\end{abstract}
\section{Introduction}
\begingroup
\widowpenalty=10000

High-DoF bimanual dexterous manipulation enables robots to grasp, hand over objects, and perform fine assembly with multifingered hands. Coordinating arms, wrists, and finger joints creates a high-dimensional, continuous, strongly coupled action space, challenging action representation, joint modeling, and accurate generation. Although VLA models such as $\pi_{0.5}$~\cite{pi05} and WAMs such as Fast-WAM~\cite{fastwam} advance robotic manipulation, applying them remains difficult: more control DoFs and action variables complicate learning complex action distributions and generating stable, interdependent continuous controls.

Research on high-DoF bimanual dexterous manipulation has mainly explored action representation, coordination modeling, and physical-interaction perception. VLA extensions and bimanual-specific action representations improve joint action modeling~\cite{dexora,hato,coordipi}, while explicit role assignments, inter-hand relationships, and phase-dependent coordination structures enhance bimanual coordination~\cite{voxactb,biroad,pacedp,bikcplus}. Other studies leverage point clouds, visuotactile information, and contact representations to improve the perception and utilization of object-interaction states~\cite{dexpointpolicy,contactgrounded}.

Despite this progress, a key question remains: \textbf{Should all action dimensions in high-DoF bimanual dexterous manipulation be generated using the same strategy?} Inter-hand coordination patterns and intra-hand contact requirements vary with task phases and physical-interaction states. As illustrated in Fig.~\ref{fig:1}(a), coordination patterns change during task execution, while the microwave task exhibits markedly uneven contact-frame ratios across fingers and hands (0.6\%--28.5\% for the left hand and 2.2\%--8.5\% for the right). These variations indicate that the roles of different action dimensions are phase- and interaction-dependent. However, standard Flow Matching-based methods typically use a shared flow time to synchronously denoise the entire action chunk and apply coordinate-wise velocity-regression losses with uniform weighting (Fig.~\ref{fig:1}(b)). This limits their ability to adapt the optimization weights and denoising priorities of individual joints to task phases and contact requirements. We therefore model inter-hand coordination to provide explicit coordination-aware conditioning and leverage future per-finger contact predictions to adapt the loss weights and denoising progress of different action dimensions.

Based on this analysis, we propose DexDual, a coordination-aware action-generation framework for high-DoF bimanual dexterous manipulation. As illustrated in Fig.~\ref{fig:1}(c), DexDual jointly incorporates inter-hand coordination and intra-hand multi-finger physical interactions into a unified action-generation process, enabling coordination-aware and contact-adaptive action generation.
The main contributions of this work are summarized as follows:
\begin{enumerate}
    \item \textbf{Bimanual Collaboration Pattern Embedding.}
    We define five bimanual coordination patterns and develop an online recognizer to predict their probability distribution from current observations and historical control information. The predicted probabilities are used to derive learnable, hand-specific pattern embeddings, which are added to the action tokens to provide explicit coordination conditioning for the action expert.

    \item \textbf{Contact-guided Action-Dimension-Adaptive Generation.}
    We leverage predicted future per-finger contact probabilities to dynamically adjust the velocity-regression loss weights of corresponding finger joints and assign group-specific local denoising schedules to different action dimensions. This enables contact-guided asynchronous Flow Matching that adapts optimization and denoising to dimension-specific contact demands.

    \item \textbf{Benchmark Evaluation and Real-Robot Validation.}
    We evaluate DexDual on DexJoCo, DexJoCo-X, and Bench2Dex using closed-loop success rate, and further validate it on two real-robot tasks. On DexJoCo, DexDual achieves average success rates of 56.67\% and 41.73\% under object and full randomization, respectively, improving over $\pi_{0.5}$ by 24.77 and 23.43 percentage points.
\end{enumerate}

\endgroup
\begin{figure*}[!t]
\centering
\includegraphics[trim=0bp 4bp 0bp 2.8bp,clip,width=\textwidth]{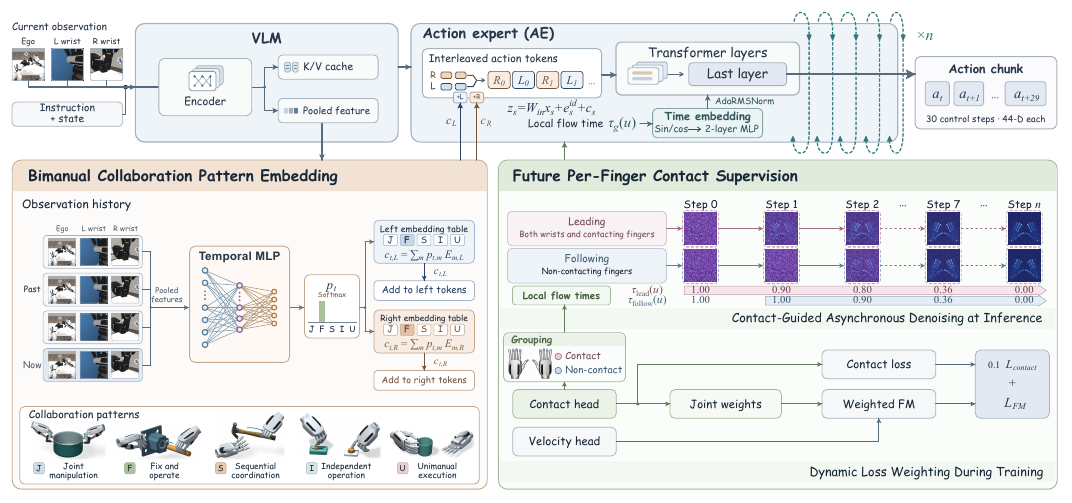}
\caption{\textbf{Overview of the DexDual architecture.} DexDual derives embeddings from the predicted probability distribution over five bimanual coordination patterns and incorporates them into the corresponding action tokens. For each time step in the action chunk, predicted per-finger contact probabilities guide joint-level loss weighting and asynchronous denoising, enabling action generation to adapt to anticipated finger--object interactions.}
\label{fig:2}
\end{figure*}
\section{Related Work}

\subsection{Bimanual Coordination and Dexterous Manipulation}

Two hands manipulating the same object often have different roles. Bi-KVIL represents their coordination through object-centric keypoint constraints~\cite{bikvil}, while VoxAct-B distinguishes acting and stabilizing arms~\cite{voxactb}. Policies can also learn these dependencies from paired observations. InterACT uses hierarchical attention over visual inputs and both arms' joint states~\cite{interact}. BiRoAD decomposes paired arm features into a symmetric component for shared motion and an antisymmetric component for role differences~\cite{biroad}.

Dexterous manipulation further requires coordinating arm and finger motions. Dexora learns joint control of two arms and multifingered hands from demonstrations~\cite{dexora}. Coordi-$\pi$ interleaves left and right arm--hand action tokens and encodes both hand identity and control timestep~\cite{coordipi}. Hand identity alone leaves the current role implicit. For example, a hand that helps position a camera may then stabilize it while the other presses the shutter.

BiKC+ infers coordination modes from contact states and their transitions to construct bimanual keyposes~\cite{bikcplus}. PACE-DP predicts future interaction relations and coordination modes to condition a diffusion policy~\cite{pacedp}. DexDual estimates a distribution over five current coordination patterns from recent observations. Each hand has its own embedding table, allowing the same pattern probabilities to condition the two hands' action tokens differently.

\subsection{Contact-Aware and Adaptive Action Generation}

Contact information can guide both policy learning and execution. PatternDex uses wrist motions and contact points inferred from human demonstrations to guide reinforcement learning~\cite{patterndex}. DeCAL uses contact to gate tactile inputs and jointly models visual and tactile dynamics~\cite{decal}. For execution, Contact-Grounded Policy maps predicted robot states and tactile feedback to targets for a compliance controller~\cite{contactgrounded}. Dexterous Point Policy predicts fingertip contacts alongside hand trajectories and applies joint offsets to exert force at the predicted contacts~\cite{dexpointpolicy}.

Generative policies also differ in how they schedule denoising across action dimensions. Diffusion Policy uses a common diffusion step for the action sequence~\cite{diffusionpolicy}, and $\pi_{0.5}$ uses a shared flow time across the action chunk~\cite{pi05}. SaND learns dimension-specific noise schedules conditioned on a skill embedding~\cite{sand}. Even within a single skill, a finger may touch the object only briefly. DexDual uses predicted per-finger contact probabilities to weight joint losses and assign joints to two predefined flow schedules at each control step. The index finger can therefore lead denoising during a shutter press and follow at other steps in the same chunk.
\raggedbottom
\section{Method}
\subsection{Overview}
To address the dynamic coordination and physical-interaction requirements of high-DoF bimanual dexterous manipulation, we propose DexDual, which integrates bimanual coordination relationships and per-finger contact information into a unified action-generation process. The model architecture is shown in Fig.~\ref{fig:2}.
\subsection{Bimanual Collaboration Pattern Embedding}

We categorize bimanual coordination into five patterns based on inter-hand interactions and task-role assignments: Joint Manipulation, Fix-and-Operate, Sequential Coordination, Independent Operation, and Unimanual Execution. These patterns are schematically illustrated in the lower-left of Fig. 2.

We develop a bimanual collaboration pattern recognizer that combines vision-language model features with historical observations to predict probabilities over the five patterns. For supervision, frame-wise coordination labels are generated from demonstrations by extracting action clustering, bimanual responses, relative poses, finger motions, inter-hand activity relationships, and historical operation order, followed by Gaussian mixture model estimation. The resulting labels are further manually verified to ensure consistency with the demonstrated bimanual collaboration patterns.

To incorporate bimanual collaboration patterns into action generation, we maintain a separate learnable pattern-embedding table for each hand, with one embedding vector corresponding to each of the five patterns. The probability distribution predicted by the pattern recognizer is used to compute a weighted sum of the corresponding embedding vectors in each table, yielding a hand-specific collaboration-pattern embedding.
\subsection{Gradient Conflict Analysis}

In Flow Matching-based action generation, the action expert learns a continuous transformation from noisy actions to target actions by predicting a velocity field. To analyze potential gradient conflicts between contact and non-contact action dimensions under a shared optimization objective, we partition the action coordinates into two sets: the contact set $K$, comprising the joints of fingers in contact with objects, and the non-contact set $N$, comprising the joints of non-contacting fingers. We separately calculate the velocity-prediction losses for the two sets and examine their gradient directions with respect to the shared trainable parameters $\theta$. Let the corresponding negative gradients be $d_K$ and $d_N$. Their directional agreement is measured using cosine similarity:

\begin{equation}
c=\frac{d_K^\top d_N}
{\|d_K\|_2\|d_N\|_2}.
\end{equation}

A value of $c<0$ indicates a gradient conflict between the two optimization objectives.

\begin{figure}[!htb]
\centering
\includegraphics[width=0.92\columnwidth]{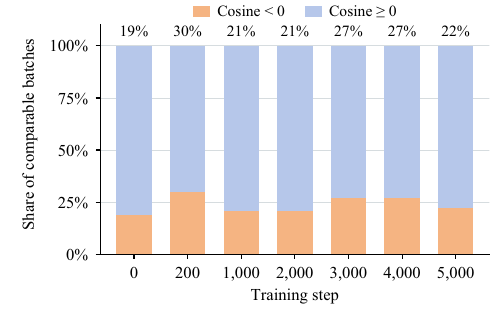}
\caption{\textbf{Gradient conflicts at different training stages.}}
\label{fig:3}
\end{figure}

We train $\pi_{0.5}$ on the DexJoCo and measure gradient conflicts between contact and non-contact action dimensions at different training stages using the same samples. As shown in Fig.~\ref{fig:3}, conflicts occur at different stages, with proportions ranging from 19\% to 30\%. This indicates inconsistent optimization directions between the two action subsets in some batches, providing empirical support for contact-aware differentiated optimization.

\begin{table*}[!t]
\centering
\caption{Success rates (\%) on five DexJoCo bimanual tasks under object (Obj) and full (Full) randomization.}
\label{tab:1}
\footnotesize
\setlength{\tabcolsep}{0.8pt}
\newcommand{\DexJoCoScore}[2]{\ensuremath{#1{\pm}#2}}
\begin{tabular*}{\textwidth}{@{\extracolsep{\fill}}l*{12}{c}@{}}
\toprule
& \multicolumn{2}{c}{Tower of Hanoi} & \multicolumn{2}{c}{Taking a Photo}
& \multicolumn{2}{c}{iPad Unlocking} & \multicolumn{2}{c}{Assembly}
& \multicolumn{2}{c}{Microwave} & \multicolumn{2}{c}{Average} \\
\cmidrule(lr){2-3}\cmidrule(lr){4-5}\cmidrule(lr){6-7}
\cmidrule(lr){8-9}\cmidrule(lr){10-11}\cmidrule(lr){12-13}
Method & Obj & Full & Obj & Full & Obj & Full & Obj & Full & Obj & Full & Obj & Full \\
\midrule
DP-T~\cite{coordipi}
  & \DexJoCoScore{24.7}{4.6} & \DexJoCoScore{0.7}{1.2}
  & \DexJoCoScore{56.7}{4.6} & \DexJoCoScore{7.3}{1.2}
  & \DexJoCoScore{8.0}{2.0} & \DexJoCoScore{2.0}{2.0}
  & \DexJoCoScore{4.7}{3.1} & \DexJoCoScore{0.0}{0.0}
  & \DexJoCoScore{73.3}{11.6} & \DexJoCoScore{21.3}{4.6}
  & 33.5 & 6.3 \\
{\footnotesize $\pi_{0.5}$}~\cite{coordipi}
  & \DexJoCoScore{15.3}{3.1} & \DexJoCoScore{15.3}{2.3}
  & \DexJoCoScore{56.7}{5.0} & \DexJoCoScore{21.3}{2.3}
  & \DexJoCoScore{12.0}{3.5} & \DexJoCoScore{0.0}{0.0}
  & \DexJoCoScore{5.3}{1.2} & \DexJoCoScore{0.0}{0.0}
  & \DexJoCoScore{70.0}{3.5} & \DexJoCoScore{54.7}{6.1}
  & 31.9 & 18.3 \\
Coordi-$\pi$~\cite{coordipi}
  & \DexJoCoScore{48.7}{1.2} & \DexJoCoScore{36.0}{2.0}
  & \DexJoCoScore{\mathbf{72.0}}{\mathbf{6.0}} & \DexJoCoScore{28.7}{9.9}
  & \DexJoCoScore{52.0}{3.5} & \DexJoCoScore{28.0}{4.0}
  & \DexJoCoScore{7.3}{1.2} & \DexJoCoScore{2.0}{2.0}
  & \DexJoCoScore{76.7}{8.3} & \DexJoCoScore{66.7}{11.7}
  & 51.3 & 32.3 \\
ARPG~\cite{arpg}
  & \DexJoCoScore{47.3}{11.5} & --
  & \DexJoCoScore{66.0}{7.2} & --
  & \DexJoCoScore{30.0}{3.5} & --
  & \DexJoCoScore{8.7}{2.3} & --
  & \DexJoCoScore{70.7}{6.1} & --
  & 44.5 & -- \\
PointWAM~\cite{pointwam}
  & \DexJoCoScore{36.0}{13.9} & \DexJoCoScore{\mathbf{47.3}}{\mathbf{6.1}}
  & \DexJoCoScore{24.0}{2.0} & \DexJoCoScore{29.3}{1.2}
  & -- & --
  & \DexJoCoScore{\mathbf{11.3}}{\mathbf{7.0}} & \DexJoCoScore{\mathbf{3.3}}{\mathbf{1.2}}
  & \DexJoCoScore{72.0}{10.0} & \DexJoCoScore{74.0}{4.0}
  & -- & -- \\
\midrule
DexDual
  & \DexJoCoScore{\mathbf{54.0}}{\mathbf{5.3}} & \DexJoCoScore{46.0}{5.3}
  & \DexJoCoScore{68.0}{7.2} & \DexJoCoScore{\mathbf{35.3}}{\mathbf{5.8}}
  & \DexJoCoScore{\mathbf{65.3}}{\mathbf{9.2}} & \DexJoCoScore{\mathbf{44.7}}{\mathbf{14.7}}
  & \DexJoCoScore{10.0}{2.0} & \DexJoCoScore{2.0}{0.0}
  & \DexJoCoScore{\mathbf{86.0}}{\mathbf{4.0}} & \DexJoCoScore{\mathbf{80.7}}{\mathbf{1.2}}
  & \textbf{56.7} & \textbf{41.7} \\
\bottomrule
\end{tabular*}
\end{table*}
\subsection{Future Per-Finger Contact Supervision}

To predict future per-finger contact states within an action chunk, we add a contact-prediction head to the final-layer features of the action expert. The head shares its feature representation with the velocity-prediction branch and outputs per-finger contact probabilities for both hands at each control step. For simulation data, finger--object contact labels are obtained directly from the physics engine. For real-robot data, these labels are generated by a vision-language model based on visual observations and subsequently verified manually.

At each control step, we compute the mean contact probability across fingers for each hand and adjust each finger's joint loss weight according to its deviation from this mean, using a scaling coefficient of 0.5. All four joints of each finger share the same weight, with above-average contact probabilities receiving higher weights and below-average probabilities receiving lower weights. The resulting weights are applied to the Flow Matching velocity-regression loss, which is jointly optimized with the contact-prediction loss:

\begin{equation}
 \begin{aligned}
 \mathcal L_{\mathrm{act}} &=
 \mathbb E\!\left[\frac{1}{44H}\sum_{h,j}
 \operatorname{sg}(w_{h,j})(v_{h,j}-v^*_{h,j})^2\right] \\
 &\quad + 0.1\,\mathcal L_{\mathrm{contact}}.
 \end{aligned}
\end{equation}

Here, $j$ indexes the 44 action dimensions, and $\operatorname{sg}$ denotes stop-gradient.
The binary cross-entropy loss for per-finger contact classification is backpropagated through the contact-prediction head to the shared action expert, updating the parameters of both the head and the action expert. For the weighted Flow Matching loss, gradients are stopped at the per-finger weights, so this term updates only the action expert.
\subsection{Contact-Prediction-Guided Asynchronous Flow Matching}

We group action dimensions according to predicted future per-finger contact probabilities to adapt their denoising progress. At each control step, both wrists and joints of fingers with contact probabilities $\geq 0.5$ form the \emph{Leading Group}, while the remaining finger joints form the \emph{Following Group}. If no finger meets this threshold, all action dimensions are denoised synchronously.

Let the global flow time be $u\in[0,1]$, with $u=1$ denoting pure noise and $u=0$ the target action. For $0.4\leq u\leq 1$, the Leading Group follows $u$, while the Following Group is shifted by 0.1 toward the noise endpoint, clipped at 1. As $u$ decreases from 0.4 to 0.3, the Following Group advances faster, closing the time gap until both groups reach 0.36 at $u=0.3$. They then follow the same schedule to complete denoising. The full schedules are given in Eq.~\eqref{eq:3}.

\begin{equation}
\begin{aligned}
\tau_{\mathrm{lead}}(u)&=
\begin{cases}
u, & 0.4\leq u\leq 1,\\
0.4u+0.24, & 0.3\leq u<0.4,\\
1.2u, & 0\leq u<0.3,
\end{cases}\\[2pt]
\tau_{\mathrm{follow}}(u)&=
\begin{cases}
\min(1,u+0.1), & 0.4\leq u\leq 1,\\
1.4u-0.06, & 0.3\leq u<0.4,\\
1.2u, & 0\leq u<0.3.
\end{cases}
\end{aligned}
\label{eq:3}
\end{equation}

During training, the action expert first processes a pure-noise action chunk, and the contact head predicts future per-finger probabilities to assign action groups. A global flow time $u$ is sampled, and the local-time schedule assigns group-specific flow times to construct a mixed-noise state. The action expert processes this state again to predict the velocity field, and the model is optimized using per-finger contact-classification supervision and dynamic loss weighting.

At inference, contact probabilities predicted from the initial pure-noise action determine the action groups and local-time nodes at each control step. Each action dimension is updated via an Euler step using the interval between adjacent local-time nodes of its assigned group.
\section{Experiments}
\begingroup
\newenvironment{experimenttable}
  {\par\medskip\noindent\begin{minipage}{\columnwidth}\centering\small}
  {\end{minipage}\par\medskip}
\subsection{Experimental Setup}

We evaluate DexDual on high-DoF bimanual dexterous manipulation tasks across three simulation benchmarks and on a real-robot platform. Our primary metric for closed-loop performance is the task success rate, defined as the proportion of trials in which the robot satisfies the task-specific success criteria.

We adopt DexJoCo~\cite{dexjoco} as our primary benchmark to evaluate manipulation performance under different levels of environmental randomization. To assess the applicability of DexDual across dexterous hand morphologies, we extend our evaluation to DexJoCo-X~\cite{dexjocox} using the LinkerHand configuration. We also evaluate DexDual on multistage manipulation tasks in Bench2Dex~\cite{bench2dex} and validate its effectiveness on two real-world bimanual dexterous manipulation tasks.
\subsection{DexJoCo Evaluation}

We evaluate DexDual on all five bimanual tasks in DexJoCo under object randomization (Obj) and full randomization (Full). The results are summarized in Table~\ref{tab:1}.

DexDual achieves average success rates of 56.67\% under Obj and 41.73\% under Full, outperforming Coordi-$\pi$ by 5.37 and 9.43 percentage points, respectively. In each setting, DexDual achieves higher success rates than Coordi-$\pi$ on four of the five tasks. The largest improvements are observed on iPad Unlocking, where the success rate increases from 52.0\% to 65.3\% under Obj and from 28.0\% to 44.7\% under Full.
\par
\subsection{DexJoCo-X Evaluation}

We evaluate DexDual on three bimanual tasks using the LinkerHand configuration of DexJoCo-X. Table~\ref{tab:2} compares DexDual with our reproductions of Ego-Pi and Coordi-$\pi$.

\begin{experimenttable}
\setlength{\abovecaptionskip}{3pt}
\captionof{table}{Success rates (\%) on three bimanual tasks in DexJoCo-X using LinkerHand.}
\label{tab:2}
\footnotesize
\setlength{\tabcolsep}{3pt}
\renewcommand{\arraystretch}{0.96}

\begin{tabular*}{\columnwidth}{@{\extracolsep{\fill}}lrrrr@{}}
\toprule
Method & Microwave & Photo & iPad Unlock & Average \\
\midrule
Ego-Pi & 80.00 & 61.33 & \textbf{56.67} & 66.00 \\
Coordi-$\pi$ & 51.33 & 22.67 & 43.33 & 39.11 \\
DexDual & \textbf{93.33} & \textbf{75.33} & 51.33 & \textbf{73.33} \\
\bottomrule
\end{tabular*}
\par\smallskip
\end{experimenttable}

DexDual achieves the highest average success rate of 73.33\%, outperforming Ego-Pi and Coordi-$\pi$ by 7.33 and 34.22 percentage points, respectively. DexDual consistently outperforms Coordi-$\pi$ across all three tasks. In particular, it achieves success rates of 93.33\% on Microwave and 75.33\% on Photo, surpassing Ego-Pi by 13.33 and 14.00 percentage points, respectively. These results further demonstrate the effectiveness of DexDual across different dexterous hand morphologies.
\par
\subsection{Bench2Dex Evaluation}

We compare DexDual with $\pi_{0.5}$~\cite{bench2dexleaderboard} on two Bench2Dex~\cite{bench2dex} tasks, Fridge Wine Interhand Pour and Fridge Fruit Shelf Sorting, across four evaluation settings: nominal (None), equivariant (Equi.), invariant (Inv.), and combined (Full).

\begin{figure}[!htb]
\centering
\setlength{\abovecaptionskip}{3pt}
\includegraphics[width=\columnwidth]{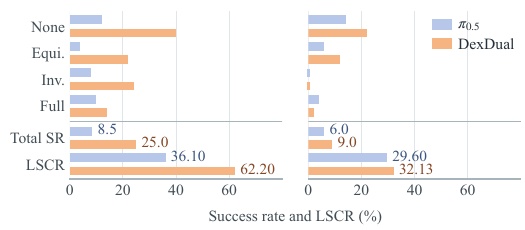}
\caption{Comparison of $\pi_{0.5}$ and DexDual on Bench2Dex. \textbf{(a)} Fridge Wine Interhand Pour. \textbf{(b)} Fridge Fruit Shelf Sorting.}
\label{fig:4}
\end{figure}

As shown in Fig.~\ref{fig:4}, DexDual achieves overall success rates of 25.0\% and 9.0\% on the two tasks, outperforming the $\pi_{0.5}$ baseline by 16.5 and 3.0 percentage points, respectively. Its corresponding LSCR scores are 62.20\% and 32.13\%, both higher than those of the baseline.
\subsection{Ablation Studies}

To quantitatively evaluate the effects of the components of DexDual on performance, we conduct ablation studies under the object-randomization (Obj) setting of DexJoCo.

\begin{experimenttable}
\captionof{table}{Module ablations under the DexJoCo Obj setting. }
\label{tab:3}
\setlength{\tabcolsep}{1pt}
\footnotesize
\renewcommand{\arraystretch}{0.96}
\begin{tabular*}{\columnwidth}{@{\extracolsep{\fill}}*{9}{c}@{}}
\toprule
\multicolumn{3}{@{}c}{Module Configuration} & \multicolumn{6}{c@{}}{Success Rate (\%)} \\
\cmidrule(r){1-3}\cmidrule(l){4-9}
\begin{tabular}{@{}c@{}}Per-finger\\contact\end{tabular} &
\begin{tabular}{@{}c@{}}Coordination\\pattern\end{tabular} &
\begin{tabular}{@{}c@{}}Async.\\FM\end{tabular} &
Hanoi & Photo & iPad & Assem. & Micro. & Avg. \\
\midrule
$\times$     & $\times$     & $\times$     & 46.00 & 56.67 & 44.00 & 6.00  & 77.33 & 46.00 \\
$\checkmark$ & $\times$     & $\times$     & 46.67 & 59.33 & 62.67 & 2.00  & 82.00 & 50.53 \\
$\times$     & $\checkmark$ & $\times$     & 56.67 & 62.67 & 66.00 & 0.67  & 70.67 & 51.33 \\
$\checkmark$ & $\checkmark$ & $\times$     & 52.00 & 63.33 & 62.67 & 8.00  & 83.33 & 53.87 \\
$\checkmark$ & $\checkmark$ & $\checkmark$ & 54.00 & 68.00 & 65.33 & 10.00 & 86.00 & 56.67 \\
\bottomrule
\end{tabular*}
\end{experimenttable}

As shown in Table~\ref{tab:3}, our reproduced Coordi-$\pi$ baseline achieves an average success rate of 46.00\%. Combining per-finger contact supervision with bimanual coordination pattern embeddings improves performance across all five tasks, raising the average success rate to 53.87\%. The combined model also achieves a higher average success rate than either component alone, suggesting that inter-hand coordination and intra-hand contact information provide complementary guidance for bimanual dexterous manipulation.

With both components in place, contact-guided asynchronous Flow Matching further increases the average success rate to 56.67\%, with consistent improvements across all five tasks. Since the synchronous variant already incorporates contact-guided loss weighting, these additional gains suggest that predicted contact information can also be effectively exploited to regulate the relative denoising progress of different action dimensions.
\subsection{Asynchronous Denoising Evaluation}

\begin{figure}[!b]
\centering
\setlength{\abovecaptionskip}{3pt}
\includegraphics[width=\linewidth]{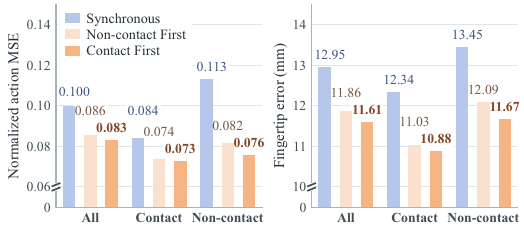}\par
\caption{Comparison of action-reconstruction errors under different denoising strategies. The vertical axes use broken scales.}
\label{fig:5}
\end{figure}

We compare synchronous, Contact First, and Non-contact First denoising. For asynchronous strategies, per-finger annotations group both wrists and contacting-finger joints as contact dimensions, with remaining finger joints assigned to non-contact dimensions. Evaluation metrics include normalized action MSE and forward-kinematic fingertip position error in the wrist coordinate frame.

As shown in Fig.~\ref{fig:5}, compared with synchronous denoising, Contact First reduces MSE by 16.8\% and wrist-frame fingertip error by 1.34~mm, while Non-contact First reduces these metrics by 14.5\% and 1.09~mm, respectively. Contact First achieves the lowest errors across all metrics, supporting the benefit of prioritizing contact-related action dimensions during denoising.
\subsection{Real-Robot Experiments}

We evaluate DexDual on a real-robot platform using two bimanual dexterous manipulation tasks: toy packing and cup stacking. Fig.~\ref{fig:6} shows representative execution sequences.

\par\medskip
\noindent\begin{minipage}{\columnwidth}
\centering
\setlength{\abovecaptionskip}{3pt}
\includegraphics[width=0.94\linewidth]{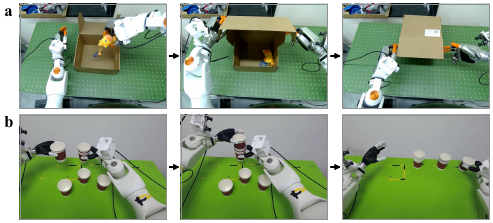}\par
\captionof{figure}{Real-robot experiments. (a) Toy packing. (b) Cup stacking.}
\label{fig:6}
\end{minipage}\par\medskip

\begin{experimenttable}
\captionof{table}{Performance on the real-robot tasks.}
\label{tab:4}
\footnotesize
\setlength{\tabcolsep}{4pt}
\begin{tabular*}{\columnwidth}{@{\extracolsep{\fill}}lcc@{}}
\toprule
Method & Toy Packing & Cup Stacking \\
\midrule
$\pi_{0.5}$ & 5/30 (16.7\%) & 8/30 (26.7\%) \\
DexDual & 16/30 (53.3\%) & 25/30 (83.3\%) \\
\bottomrule
\end{tabular*}
\end{experimenttable}

As shown in Table~\ref{tab:4}, DexDual achieves higher success rates than $\pi_{0.5}$ on both tasks. On toy packing and cup stacking, DexDual achieves success rates of 53.3\% and 83.3\%, respectively. These results demonstrate its capability for high-DoF bimanual dexterous manipulation in real-world.
\endgroup
\section{Conclusion and Next-Stage Research Plan}

DexDual integrates coordination-pattern embeddings and future per-finger contact predictions to adapt action generation. Across five bimanual tasks in DexJoCo, DexDual achieves average success rates of 56.67\% and 41.73\% under object and full randomization, respectively, improving over $\pi_{0.5}$ by 24.77 and 23.43 percentage points. Further evaluations on DexJoCo-X, Bench2Dex, and two real-robot tasks also demonstrate its effectiveness.
Although our experiments demonstrate the effectiveness of DexDual, several aspects warrant further investigation.
\textbf{The next stage} will focus on further refining DexDual. Specifically, we will investigate \textbf{adaptive local-time allocation mechanisms}, systematically examining the design of different local denoising schedules and the conditions under which they are effective, with the aim of reducing reliance on fixed contact thresholds and predefined denoising schedules. We will also conduct a \textbf{theoretical analysis of asynchronous denoising} to elucidate how differences in denoising progress across action dimensions affect high-DoF action generation.

\end{document}